\documentclass[letterpaper]{article} 
\usepackage{aaai2027}  
\usepackage[hyphens]{url}  
\usepackage{graphicx} 
\usepackage{subcaption}
\usepackage{natbib}  
\usepackage{caption} 
\usepackage{algorithm}
\usepackage{algorithmic}

\usepackage{tabularx}

\usepackage{amsmath,amssymb,amsfonts}
\usepackage{mathtools}
\DeclareMathOperator{\TopK}{TopK}
\DeclareMathOperator{\TopM}{TopM}
\DeclareMathOperator{\Top}{Top} 
\DeclareMathOperator{\SiLU}{SiLU}

\newcommand{\norm}[1]{\left\|#1\right\|}
\newcommand{\abs}[1]{\left|#1\right|}

\usepackage{newfloat}
\usepackage{listings}
\DeclareCaptionStyle{ruled}{labelfont=normalfont,labelsep=colon,strut=off} 
\floatstyle{ruled}
\newfloat{listing}{tb}{lst}{}
\floatname{listing}{Listing}

\usepackage{booktabs}

\title{ET-IEU: Entropy-Tempered Intrinsic Expert Uncertainty\\for Routing in Mixture-of-Experts Language Models{}}

\author{
Xinyu Zhu\textsuperscript{1,*},
Zhen Zhou\textsuperscript{1,*},
Hong Li\textsuperscript{1},
Yunyang Shi\textsuperscript{2},
Zhiyuan Liu\textsuperscript{1,$\dagger$},
Li Liuzheng\textsuperscript{1}
}
\affiliations{
\textsuperscript{1} School of Transportation, Southeast University \\
\textsuperscript{2} School of Artificial Intelligence and Computer Science, Jiangnan University 
}

\begin{document}

\maketitle

\begin{abstract}
Mixture-of-Experts (MoE) architectures have emerged as an effective paradigm for scaling large language models (LLMs) by enabling conditional computation over a large number of specialized experts. However, existing sparse routing mechanisms primarily determine expert selection according to router-estimated token–expert affinity, which captures relative preference among experts but does not explicitly characterize whether a selected expert provides reliable and stable responses for the current token representation. Such a limitation becomes particularly relevant during large-scale adaptation, where repeated routing decisions continuously reshape the allocation of optimization signals across experts.
To address this gap, we propose \textbf{E}ntropy-\textbf{T}empered \textbf{I}ntrinsic \textbf{E}xpert \textbf{U}ncertainty (ET-IEU), an uncertainty-aware routing framework that retains the pretrained router as the proposal mechanism while selectively revisiting ambiguous assignments. ET-IEU characterizes expert-internal uncertainty through activation-space evidence deviation and evidence-guided local instability, while router entropy controls when and how strongly these signals refine candidate rankings. The method introduces no additional trainable parameters or uncertainty-prediction heads and leaves checkpoint parameterization unchanged. 
We evaluate ET-IEU on Qwen3-30B-A3B across knowledge, language-understanding, and commonsense benchmarks. ET-IEU improves several downstream evaluations, including knowledge and language-understanding benchmarks, while maintaining stable routing behavior under selective expert reassignment. Further analysis reveals that expert-internal uncertainty provides complementary information beyond conventional router affinity, highlighting a new perspective for developing more reliable sparse MoE routing mechanisms.

\end{abstract}


\section{Introduction}

Sparse Mixture-of-Experts (MoE) architectures scale large language models (LLMs) by activating only a small subset of parameters for each token \citep{shazeer2017outrageously,lepikhin2020gshard,fedus2021switch}. This efficiency depends on the router, which assigns tokens to experts and thereby shapes both the computation performed by the model and the training signals received by individual experts. Recent analyses have connected routing behavior with context, expert specialization, output geometry, and layerwise diversity \citep{lo2024closer,fan2024towards,arnold2024routing,olson2025probing}. Routing is therefore more than a mechanism for balancing computation; it also organizes how expert knowledge is used and updated.

Most sparse routers select experts according to learned token–expert affinity. The resulting scores are effective proposals, but they do not directly describe how well a candidate expert supports the current token. This distinction is easy to overlook when the router is decisive and becomes important near a routing boundary, where several experts receive similar scores. The issue is particularly relevant during continued pretraining. Aggregate routing statistics can remain stable under distribution shift \citep{therien2025continual}, even though counterfactual evaluation reveals routing-fragile tokens for which better equal-compute expert sets exist \citep{yoon2026when}. Repeated local choices may then affect how adaptation signals are distributed among experts.

Uncertainty-aware MoE methods offer a natural way to identify such ambiguous decisions. Router entropy and confidence have been used to adjust expert computation, specialization, and load balancing \citep{wu2024gw,park2025many,chen2026uncertainty}, while probabilistic approaches model uncertainty over routing scores or expert subsets \citep{li2026variational}. These methods characterize uncertainty in the routing distribution. A different question remains: among the experts already considered plausible by the router, which candidates are better supported by their own internal responses? Studies of pretrained LLMs suggest that hidden representations and their dynamics contain useful reliability signals \citep{ahdritz2024distinguishing,cohen2025pretrained,gao2025flue,bu2026sampling}, but this evidence has rarely been studied at the level of a token–expert pair.

We introduce Entropy-Tempered Intrinsic Expert Uncertainty (ET-IEU), a candidate-reranking framework for sparse MoE language models. ET-IEU keeps the pretrained router as the source of plausible candidates and evaluates them from the expert side. It considers two complementary signals: activation-space evidence deviation, which reflects whether the current response is supported by an expert's routing history, and evidence-guided local instability, which reflects the sensitivity of that response around the current representation. These signals are compared within the candidate set rather than treated as calibrated predictive uncertainty.

Router confidence and expert reliability are not equivalent: the former reflects learned relative preference, whereas the latter is defined here by empirical activation support and directional local stability. ET-IEU therefore uses expert-internal uncertainty estimates as complementary evidence for ambiguous routing decisions.

We evaluate ET-IEU on Qwen3-30B-A3B during continued pretraining and conduct downstream evaluations on representative benchmarks, including MMLU, C-Eval and BoolQ. We further analyze routing behavior and expert utilization to examine the effect of expert-side uncertainty on sparse routing decisions.

Our main contributions are as follows:
\begin{itemize}
    \item We distinguish router-side ambiguity from expert-side empirical support and local response stability, providing a candidate-level view of uncertainty for sparse MoE routing.
    \item We propose ET-IEU, which combines two expert-internal uncertainty signals with entropy-tempered selective reranking while retaining the pretrained router as the proposal mechanism.
    \item We show on Qwen3-30B-A3B continued pretraining that ET-IEU improves the reported core downstream average while preserving most pretrained top-k assignments, and we analyze this behavior through routing diagnostics and component ablations.
\end{itemize}

\section{Related Work}

\subsection{MoE Routing and Model Adaptation}
Sparse MoE models increase capacity through conditional expert activation \citep{shazeer2017outrageously,lepikhin2020gshard,fedus2021switch}. Learned routing generally improves over simpler assignment policies \citep{dikkala2023benefits}, while empirical studies show that routing design affects expert diversity, utilization, convergence, and the compute–performance trade-off \citep{fan2024towards,lo2024closer}. Other analyses connect expert selection with token semantics and context \citep{arnold2024routing,olson2025probing}. Together, these findings show that routing quality cannot be reduced to load balance alone.

Model adaptation adds a temporal dimension to routing. Continued-pretraining studies examine how distribution shift, replay, and training order affect knowledge acquisition and retention \citep{ke2023continual,yildiz2024investigating,wang2025learning}. For MoE models, aggregate router behavior can remain robust under substantial shifts \citep{therien2025continual}, yet token-level counterfactual analysis identifies cases with better equal-compute alternatives \citep{yoon2026when}. Related work modifies routing for multilingual post-pretraining or recalibrates it after expert compression \citep{zhou2024moe,hyeon2026retraining}. ET-IEU instead considers a local correction within the candidate set of an existing router.

\subsection{Uncertainty-Aware MoE Routing}
Router entropy is a common measure of ambiguity among expert scores. GW-MoE intervenes on tokens with uncertain routing outcomes \citep{wu2024gw}, MASS adapts expert activation according to routing confidence and specialization \citep{park2025many}, and uncertainty-aware routing based on MoE dynamics regulates expert expansion and load balancing \citep{chen2026uncertainty}. Earlier work also used expert-generated predictive uncertainty for scheduling \citep{zheng2019self}. These approaches establish uncertainty as a useful control signal, although the signal is typically obtained from the router distribution or an added prediction head.

Probabilistic methods offer a complementary formulation by placing uncertainty over routing scores, temperatures, or expert subsets \citep{li2026variational}. ET-IEU does not learn a posterior routing distribution. It uses entropy to control intervention and derives the candidate ordering from expert-internal evidence, preserving a clear division between router-side ambiguity and expert-side assessment.

\subsection{Internal Uncertainty and Expert-Side Signals}
Uncertainty quantification for LLMs commonly relies on output probabilities, calibration, self-evaluation, or repeated sampling \citep{kadavath2022language,xiao2022uncertainty,chen2022close}. Recent work turns instead to internal representations. Hidden states encode multiple uncertainty-related factors \citep{ahdritz2024distinguishing,cohen2025pretrained}, and sampling-free methods use representation aggregation or hidden-state dynamics to estimate response reliability \citep{gao2025flue,zhou2025can,bu2026sampling}. Their target is usually a response or sequence; ET-IEU studies the more local relation between one token and one candidate expert.

Expert-side work further suggests that router scores do not fully reveal the quality of expert behavior. MoDE addresses restricted expert learning through mutual distillation \citep{xie2024mode}, while token-level learning studies show substantial variation in training difficulty and utility \citep{chang2023characterizing,thirukovalluru2024sequence,lin2024not}. ET-IEU differs from these approaches in both object and use: it derives candidate-relative evidence from existing expert states and applies it directly to expert selection, rather than modifying expert supervision or selecting training data.

\section{ Method}
We present Entropy-Tempered Intrinsic Expert Uncertainty (ET-IEU), a training-time candidate reranking framework for continued pretraining of sparse Mixture-of-Experts (MoE) language models. Standard MoE routers rank experts according to learned token–expert affinity, but do not explicitly assess the expert-specific uncertainty associated with each candidate. ET-IEU retains the pretrained router as a proposal mechanism and quantifies intrinsic expert uncertainty using two complementary internal signals: activation-space evidence deviation and evidence-guided local instability. It then applies entropy-tempered selective rerouting to ambiguous routing decisions while retaining the original router logits for mixture weighting. ET-IEU introduces no additional trainable parameters and preserves the expert architecture, checkpoint parameterization, and the number of fully dispatched experts per token.
\subsection{Preliminaries and Framework Overview}
Consider the MoE layer, where $l$ indexes the MoE layers in the backbone. Let $\mathbf{h}_t^{(l)}$ denote the hidden representation of token $t$, with $d$ being the model hidden dimension. The pretrained router produces logits over $E$ experts:
\begin{equation}
z^{(l)}_{t} = W^{(l)}_r \mathbf{h}^{(l)}_t \in \mathbb{R}^E
\end{equation}

We denote its \(e\)-th component by \(z_{t,e}^{(l)}\).

The router selects the original top-$k$ expert set $\mathcal{S}_t^{(l)}$, and the corresponding MoE output is computed as 
\begin{equation}
\mathbf{y}_t^{(l),\text{orig}} = \sum_{e\in\mathcal{S}_t^{(l)}} g_{t,e}^{(l),\text{orig}} f_e^{(l)}\left(\mathbf{h}_t^{(l)}\right)
\end{equation}
where
\begin{equation}
g_{t,e}^{(l),\text{orig}} = \frac{\exp\left(z_{t,e}^{(l)}\right)}{\sum_{j\in\mathcal{S}_t^{(l)}} \exp\left(z_{t,j}^{(l)}\right)},\quad e\in\mathcal{S}_t^{(l)}
\end{equation}
Although $\mathbf{z}_t^{(l)}$ captures the pretrained router’s token–expert preference, it does not indicate whether the response of expert $e$ is supported by its routing-conditioned activation distribution or whether the expert is locally stable around $\mathbf{h}_t^{(l)}$. ET-IEU therefore does not replace the pretrained router; instead, it uses expert-internal uncertainty to refine ambiguous decisions within a local candidate set while preserving the router’s learned preference.
When several experts receive similar router logits, the original top-$k$ selection becomes sensitive to small score variations. ET-IEU addresses this ambiguity by expanding the original selection into a local top-$m$ candidate set:
\begin{equation}
\mathcal{C}_t^{(l)} = \TopM\left(\mathbf{z}_t^{(l)}, m\right),\quad k < m \le E
\end{equation}
We fix $m=2k$ throughout all experiments. Restricting uncertainty estimation to $\mathcal{C}_t^{(l)}$ preserves the pretrained router’s coarse expert preference and avoids evaluating all experts. Within this candidate set, ET-IEU estimates the token-conditioned uncertainty of each statistically valid candidate expert and constructs an entropy-tempered score for reranking. Rerouting is restricted to a predefined fraction of high-entropy tokens, and a proposed expert set is adopted only when it reduces the mean selected uncertainty under the same candidate-relative metric. The complete procedure is summarized in Figure 1.
\begin{figure*}[t]
\centering
\includegraphics[width=1\linewidth]{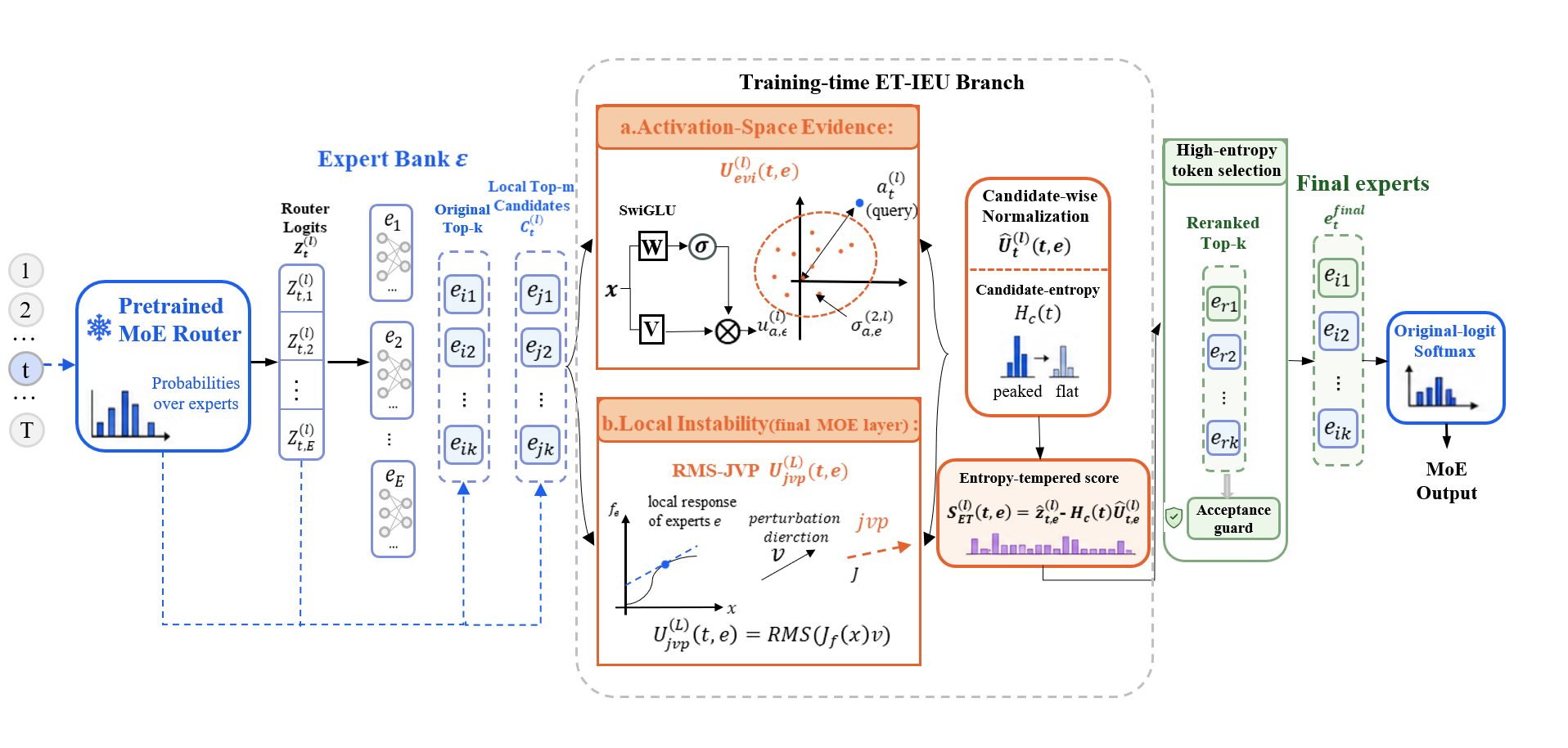} 
\caption{Overview of the proposed ET-IEU framework.}
\label{fig:pipeline}
\end{figure*}

\subsection{Intrinsic Expert Uncertainty Estimation}
ET-IEU operationalizes intrinsic expert uncertainty using two complementary internal quantities: activation-space evidence deviation uncertainty and evidence-guided local instability. We do not assume that these quantities form an exact Bayesian posterior. Instead, they provide a tractable expert-internal uncertainty estimate for comparing candidate experts of the same token.
We consider SwiGLU experts, which are widely adopted in contemporary MoE language models. For candidate expert $e$, the intermediate activation induced by token $t$ is
\begin{equation}
\left[\mathbf{q}_{t,e}^{(l)},\; \mathbf{u}_{t,e}^{(l)}\right] = \mathbf{h}_t^{(l)} W_{1,e}^{(l)}
\end{equation}
\begin{equation}
\mathbf{a}_{t,e}^{(l)} = \SiLU\left(\mathbf{q}_{t,e}^{(l)}\right) \odot \mathbf{u}_{t,e}^{(l)}
\end{equation}
where $W_{1,e}^{(l)}$ denotes the concatenated gate- and up-projection matrices of expert $e$, and $\odot$ denotes element-wise multiplication. The expert output is written as
\begin{equation}
f_e^{(l)}\left(\mathbf{h}_t^{(l)}\right) = \mathbf{a}_{t,e}^{(l)} W_{2,e}^{(l)}
\end{equation}

For each expert, ET-IEU maintains the running mean and diagonal variance of the SwiGLU activations observed under the current routing policy. The statistics are updated only from token–expert pairs that are executed in the final expert forward pass. We define activation-space evidence deviation uncertainty as the average diagonal Mahalanobis distance between the current activation and this routing-conditioned empirical distribution:
\begin{equation}
U_{t,e}^{\text{evi},(l)} = \frac{1}{d_a}\sum_{j=1}^{d_a} \frac{\left(a_{t,e,j}^{(l)} - \mu_{a,e,j}^{(l)}\right)^2}{\sigma_{a,e,j}^{2(l)} + \epsilon}
\end{equation}
A larger $U_{t,e}^{\text{evi},(l)}$ indicates that the current token induces an activation with weaker support under the expert’s routing-conditioned activation distribution. This candidate-specific quantity operationalizes evidence uncertainty without requiring a Bayesian parameter posterior or an additional uncertainty prediction head. It is compared only within the router-proposed candidate set of the same token, where scale differences across experts and layers are removed by candidate-relative normalization.

Activation-space evidence deviation characterizes the empirical support of the current expert response, but it does not describe how rapidly that response changes around the current token. ET-IEU therefore complements evidence uncertainty with an evidence-guided local instability measure. For each expert, we maintain the running mean and diagonal variance $\boldsymbol{\mu}_{h,e}^{(l)},\boldsymbol{\sigma}_{h,e}^{2(l)}$ of the hidden representations dispatched to that expert. The evidence-guided standardized direction is defined as
\begin{equation}
\mathbf{r}_{t,e}^{(l)} = \frac{\mathbf{h}_t^{(l)} - \boldsymbol{\mu}_{h,e}^{(l)}}{\sqrt{\boldsymbol{\sigma}_{h,e}^{2(l)} + \epsilon}}
\end{equation}
\begin{equation}
\mathbf{v}_{t,e}^{(l)} = \frac{\mathbf{r}_{t,e}^{(l)}}{\norm{\mathbf{r}_{t,e}^{(l)}} + \epsilon}
\end{equation}
Unlike a random perturbation, $\mathbf{v}_{t,e}^{(l)}$ follows the standardized direction in which the current token departs from the input distribution historically observed by expert $e$. We measure the corresponding local instability using the root-mean-square norm of the Jacobian-vector product (JVP):
\begin{equation}
\mathbf{j}_{t,e}^{(l)} = J_{f_e^{(l)}}\left(\mathbf{h}_t^{(l)}\right) \mathbf{v}_{t,e}^{(l)}
\end{equation}
\begin{equation}
U_{t,e}^{\text{jvp},(l)} = \sqrt{\frac{1}{d}\norm{\mathbf{j}_{t,e}^{(l)}}^2}
\end{equation}
To bound the candidate-probing overhead, ET-IEU evaluates RMS-JVP only in the final MoE layer $l=L$, where the hidden representations contain the most accumulated contextual information. Earlier MoE layers rely solely on activation-space evidence deviation:
\begin{equation}
U_{t,e}^{\text{jvp},(l)} = 0,\quad l < L
\end{equation}
For SwiGLU experts, the JVP is computed analytically without explicitly materializing the Jacobian; the complete derivation is provided in Supplementary Appendix A.

Raw router logits, evidence uncertainty, and local instability may differ substantially in scale between tokens, experts, and layers. ET-IEU therefore performs candidate-relative normalization within the top-$m$ candidate set of each token. Let $n_e^{(l)}$ denote the number of valid observations accumulated for expert $e$ in layer $l$. We define the statistically valid candidate set as
\begin{equation}
\mathcal{V}_t^{(l)} = \left\{ e\in\mathcal{C}_t^{(l)} \,\bigg|\, n_e^{(l)} \ge n_{\text{min}} \right\}
\end{equation}
where $n_{\text{min}}$ is the minimum number of observations required to estimate the expert statistics, and we require $\abs{\mathcal{V}_t^{(l)}} \ge 2$ to perform normalization. Candidate-relative moments are computed only over $\mathcal{V}_t^{(l)}$. For a candidate-level quantity $x$, we define the normalized score:
\begin{equation}
\widehat{x}_{t,e}^{(l)} = \frac{x_{t,e}^{(l)} - \mu_t^{(l)}(x)}{\sigma_t^{(l)}(x) + \epsilon},\quad e\in\mathcal{V}_t^{(l)}
\end{equation}
where $\mu_t^{(l)}(x)$ and $\sigma_t^{(l)}(x)$ are the mean and standard deviation computed over $\mathcal{V}_t^{(l)}$, respectively.

Let $L$ denote the final MoE layer. For $l<L$, ET-IEU uses the normalized evidence uncertainty:
\begin{equation}
\widehat{U}_{t,e}^{(l)} = \widehat{U}_{t,e}^{\text{evi},(l)},\quad l < L
\end{equation}
At $l=L$, ET-IEU combines the separately normalized evidence and instability terms using a fixed equal-weight average:
\begin{equation}
\widehat{U}_{t,e}^{(L)} = \frac{1}{2}\left(\widehat{U}_{t,e}^{\text{evi},(L)} + \widehat{U}_{t,e}^{\text{jvp},(L)}\right)
\end{equation}
Candidate-relative normalization is performed only when $\abs{\mathcal{V}_t^{(l)}} \ge 2$. Otherwise, ET-IEU keeps the original top-$k$ assignment for token $t$. This token-wise validity criterion allows rerouting to begin without requiring all experts in a layer to accumulate sufficient statistics.

\subsection{Entropy-Tempered Selective Rerouting}
Candidate-set entropy quantifies the ambiguity of the pretrained router among the locally plausible experts. We first normalize the router logits over $\mathcal{C}_t^{(l)}$ to obtain categorical probabilities:
\begin{equation}
p_{t,e}^{(l)} = \frac{\exp\left(z_{t,e}^{(l)}\right)}{\sum_{j\in\mathcal{C}_t^{(l)}} \exp\left(z_{t,j}^{(l)}\right)},\quad e\in\mathcal{C}_t^{(l)}
\end{equation}
The normalized candidate entropy is
\begin{equation}
H_C(t) = -\frac{1}{\log m}\sum_{e\in\mathcal{C}_t^{(l)}} p_{t,e}^{(l)} \log p_{t,e}^{(l)},\quad H_C(t) \in [0,1]
\end{equation}

In parallel, ET-IEU standardizes the router logits within the same candidate set to obtain $\widehat{z}_{t,e}^{(l)}$. The entropy-tempered candidate score is then defined as
\begin{equation}
S_{\text{ET},t,e}^{(l)} = \widehat{z}_{t,e}^{(l)} - H_C(t) \cdot \widehat{U}_{t,e}^{(l)}
\end{equation}
A low $H_C(t)$ indicates a decisive router distribution, in which case the corrected ranking remains dominated by the pretrained router preference. As the candidate entropy increases, intrinsic expert uncertainty receives greater influence in the ranking. The proposed reranked expert set is
\begin{equation}
\widetilde{\mathcal{S}}_t^{(l)} = \TopK\left(\left\{S_{\text{ET},t,e}^{(l)} \,\bigg|\, e\in\mathcal{C}_t^{(l)}\right\}, k\right)
\end{equation}

ET-IEU concentrates rerouting on the most ambiguous decisions by retaining only the highest-entropy fraction of statistically valid tokens in each batch. Let $\mathcal{B}_{\text{valid}}^{(l)}$ denote the set of tokens satisfying $\abs{\mathcal{V}_t^{(l)}} \ge 2$. The entropy-eligible token set is defined as
\begin{equation}
\mathcal{A}^{(l)} = \Top_{\left\lceil \rho \abs{\mathcal{B}_{\text{valid}}^{(l)}} \right\rceil}
\left(\left\{ H_C(t) \,\bigg|\, t \in \mathcal{B}_{\text{valid}}^{(l)} \right\}\right)
\end{equation}
Here, $\rho \in [0,1]$ controls the routing intervention budget. Within $\mathcal{A}^{(l)}$, entropy continues to act as a token-specific modulation factor through $S_{\text{ET},t,e}^{(l)}$; tokens outside $\mathcal{A}^{(l)}$ retain their original top-$k$ assignments.

To maintain consistency between the reranking objective and the adopted expert set, ET-IEU compares the mean candidate-relative uncertainty of the original and proposed selections:
\begin{equation}
\overline{U}_{t,\text{orig}}^{(l)} = \frac{1}{k}\sum_{e\in\mathcal{S}_t^{(l)}} \widehat{U}_{t,e}^{(l)},\quad
\overline{U}_{t,\text{prop}}^{(l)} = \frac{1}{k}\sum_{e\in\widetilde{\mathcal{S}}_t^{(l)}} \widehat{U}_{t,e}^{(l)}
\end{equation}
The uncertainty-consistent final expert set is
\begin{equation}
\mathcal{S}_t^{* (l)} =
\begin{cases}
\widetilde{\mathcal{S}}_t^{(l)}, & t\in\mathcal{A}^{(l)} \text{ and } \overline{U}_{t,\text{prop}}^{(l)} < \overline{U}_{t,\text{orig}}^{(l)},\\
\mathcal{S}_t^{(l)}, & \text{otherwise}.
\end{cases}
\end{equation}
This rule requires the adopted proposal to reduce the same candidate-relative IEU score used for reranking. It enforces objective consistency at routing time, while downstream accuracy and component ablations evaluate whether this consistency improves the trained model.

ET-IEU uses the uncertainty-corrected score only for discrete expert selection. Once $\mathcal{S}_t^{* (l)}$ is determined, the mixture weights are recomputed from the original router logits:
\begin{equation}
g_{t,e}^{*(l)} = \frac{\exp\left(z_{t,e}^{(l)}\right)}{\sum_{j\in\mathcal{S}_t^{* (l)}} \exp\left(z_{t,j}^{(l)}\right)},\quad e\in\mathcal{S}_t^{* (l)}
\end{equation}
The final MoE output is
\begin{equation}
\mathbf{y}_t^{(l),\text{final}} = \sum_{e\in\mathcal{S}_t^{* (l)}} g_{t,e}^{*(l)} f_e^{(l)}\left(\mathbf{h}_t^{(l)}\right)
\end{equation}
Consequently, ET-IEU refines the active expert set without replacing the pretrained router. Intrinsic expert uncertainty contributes to candidate selection, whereas the original router logits continue to determine how the selected expert outputs are combined.

\subsection{Training and Efficiency}
ET-IEU operates as a training-time routing policy during continued pretraining. During the first $T_w$ optimization steps, the model follows the original top-$k$ routing while collecting the routing-conditioned input and activation statistics of the executed experts:
\begin{equation}
\mathcal{S}_t^{* (l)} = \mathcal{S}_t^{(l)},\quad s < T_w
\end{equation}
After warm-up, selective rerouting is enabled for tokens satisfying the candidate-level validity criterion $\abs{\mathcal{V}_t^{(l)}} \ge 2$. Candidate probing, uncertainty estimation, and reranking are performed in a stop-gradient branch and introduce no additional trainable parameters, uncertainty labels, or auxiliary prediction heads. The training objective remains unchanged:
\begin{equation}
\mathcal{L} = \mathcal{L}_{\text{LM}} + \lambda_{\text{bal}} \mathcal{L}_{\text{bal}}
\end{equation}

ET-IEU preserves the number of fully executed experts but introduces candidate-probing overhead during training. Evidence estimation requires the first projection and SwiGLU activation for the $m$ candidate experts, while the final MoE layer additionally evaluates one analytical directional pass for RMS-JVP. After reranking, only the selected $k$ experts undergo the standard complete expert forward computation and token dispatch. We report wall-clock step time in the main text and provide throughput and logged memory statistics in the supplementary material.

\section{Experiments}

\subsection{Experimental Setup}
\textbf{Models and Training.} We conduct controlled continued pre‑training experiments on Qwen3‑30B‑A3B, a sparse MoE language model with 128 experts and eight activated experts per token. All variants are initialized from the same checkpoint and trained on C4 \cite{raffel2020exploring} for 1,000 steps, corresponding to approximately \(2.10\,\text{B}\) training tokens. We use a sequence length of 8,192, a global batch size of 256, and an identical cosine learning‑rate schedule across all runs. Unless otherwise specified, ET‑IEU uses an intervention budget of \(\rho=0.3\). We additionally consider \(\rho=0.2\) and Full intervention, where all tokens with valid candidate statistics are eligible for reranking. Complete optimization and distributed‑training configurations are in Supplementary Appendix B.

\textbf{Evaluation.} We evaluate the resulting checkpoints on C‑Eval \cite{huang2023ceval}, MMLU \cite{hendrycks2021measuring}, and BoolQ \cite{clark2019boolq}, covering Chinese knowledge, multi‑domain understanding, and reading comprehension, respectively. We report accuracy on each benchmark and their macro average. All models are evaluated with identical prompts and decoding configurations. Exact dataset splits, shot settings, prompt templates, decoding parameters, and answer-extraction rules are provided in Supplementary Appendix B. Vanilla continued pretraining (Vanilla CPT)serves as the primary baseline, while budget variants and ablations of JVP and acceptance are used for sensitivity and component analyses.

\section{Results and Analysis}

\subsection{Main Results}

Table 1 summarizes downstream performance after controlled continued pre‑training. ET‑IEU improves the three‑task macro average from 81.20 to 81.93 (+0.73 points). The largest gain occurs on BoolQ (+1.93), for which a paired bootstrap yields a 95\% confidence interval of \([+1.16,+2.72]\) points, while the smaller positive changes on C‑Eval (+0.12) and MMLU (+0.14) indicate that selective rerouting preserves performance on the two knowledge‑intensive benchmarks. Complete statistical and evaluation details are provided in Supplementary Appendices B and D.

\begin{table}[tb]
\centering
\small
\setlength{\tabcolsep}{4.5pt}
\begin{tabular}{l r r r r r}
\toprule
Method & C-Eval & MMLU & BoolQ & Avg. & $\Delta$ \\
\midrule
Vanilla CPT & 81.59 & 78.81 & 83.21 & 81.20 & --- \\
ET-IEU ($\rho=0.3$) & \textbf{81.71} & \textbf{78.95} & \textbf{85.14} & \textbf{81.93} & \textbf{+0.73} \\
\bottomrule
\end{tabular}
\caption{Downstream accuracy (\%). $\Delta$ denotes the macro‑average improvement over Vanilla CPT.}
\label{tab:main_results}
\end{table}

\subsection{Accuracy–Intervention Trade-off}

\begin{figure}[tb]
\centering
\includegraphics[width=0.8\linewidth]{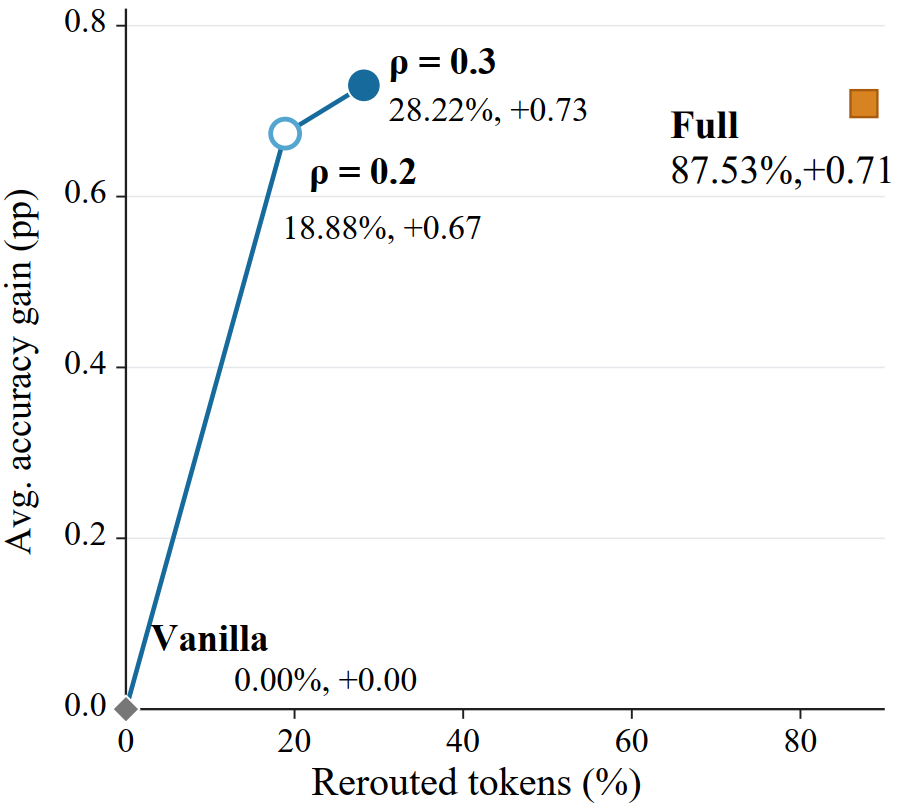}
\caption{Accuracy–intervention trade-off. Average accuracy gain over Vanilla CPT versus the realized rerouting ratio.}
\label{fig:pareto}
\end{figure}

Downstream accuracy alone does not distinguish targeted routing correction from improvements obtained by indiscriminately modifying more assignments. We therefore relate macro-average accuracy gain to the realized rerouting ratio in Figure~\ref{fig:pareto}. Each point denotes one evaluated routing policy; Full is shown as an ungated intervention rather than a larger value on the same rho scale.

All evaluated ET-IEU settings improve over Vanilla CPT, but their routing footprints differ sharply. The default rho=0.3 setting obtains the largest average gain (+0.73) with \(28.22\%\)actual rerouting, whereas Full modifies\(87.53\%\) of valid assignments for a comparable +0.71 gain. Thus, the advantage of $\rho=0.3$ is routing economy: it preserves more of the pretrained top-k structure while matching Full-level downstream utility.

Table~\ref{tab:budget} details how each nominal budget translates into accepted and realized routing modifications.

\begin{table}[tb]
\centering
\scriptsize
\setlength{\tabcolsep}{2.2pt}
\begin{tabularx}{\linewidth}{l *{7}{>{\centering\arraybackslash}X}}
\toprule
Setting & Avg. & $\Delta$ & Admitted & Accepted & Rerouted & Top‑$k$ Ov. & $\Delta\bar U$ \\
\midrule
$\rho=0.2$ & 81.88 & +0.67 & 20.02\% & 19.05\% & 18.88\% & \textbf{95.56\%} & $-0.181$ \\
$\rho=0.3$ & \textbf{81.93} & \textbf{+0.73} & 30.00\% & 28.48\% & 28.22\% & 93.41\% & $-0.268$ \\
Full & 81.91 & +0.71 & 100.00\% & 88.45\% & 87.53\% & 79.71\% & \textbf{$-0.800$} \\
\bottomrule
\end{tabularx}
\caption{Sensitivity to the intervention budget. Top‑$k$ Ov. denotes Top‑$k$ overlap. Routing ratios are calculated over statistically valid tokens.\(\Delta\bar U\) denotes the mean change in the candidate-relative IEU score; more negative values indicate a larger reduction under the ET-IEU criterion.}
\label{tab:budget}
\end{table}

Increasing the budget strengthens uncertainty reduction but progressively decreases routing preservation. Although Full reaches \(\Delta\bar U=-0.800\), it does not improve the downstream average beyond the selective settings. In contrast, \(\rho=0.3\) preserves \(93.41\%\) of the original top-\(k\) set—\(13.70\) points more than Full—while attaining the highest macro average, demonstrating the importance of balancing uncertainty reduction and routing preservation.

\subsection{Mechanistic Analysis}

\begin{figure*}[tb]
\centering
\includegraphics[width=0.95\textwidth]{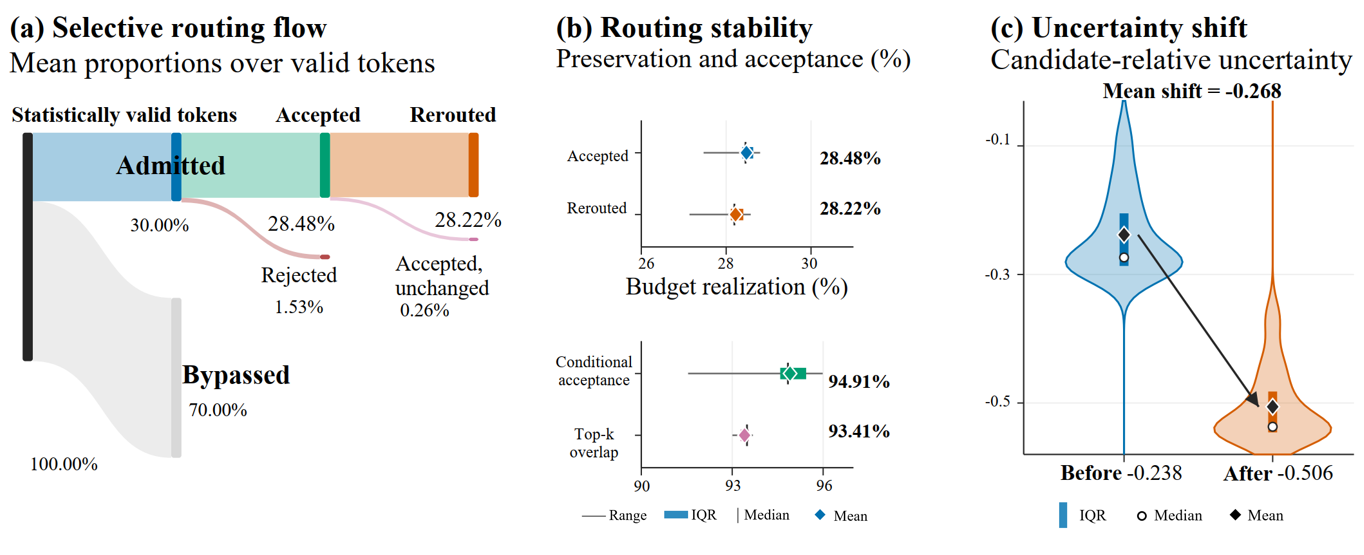}
\caption{Routing behavior of ET-IEU (\(\rho=0.3\)). (a) Selective routing flow. (b) Acceptance and top-\(k\) preservation. (c) Uncertainty before and after reranking. All statistics are computed over 93 post-warm-up measurement points.}
\label{fig:routing_behavior}
\end{figure*}

Figure~\ref{fig:routing_behavior} examines the routing mechanism underlying this trade-off. ET-IEU admits \(30.00\%\) of valid tokens, accepts \(28.48\%\), and ultimately reroutes \(28.22\%\).

The conditional acceptance rate reaches \(94.91\%\), while the final assignments retain a \(93.41\%\) top-\(k\) overlap. Candidate-relative uncertainty decreases from \(-0.238\) to \(-0.506\), yielding a mean shift of \(-0.268\).These diagnostics quantify the candidate-relative IEU reduction realized by the acceptance rule while showing that most pretrained assignments are preserved; downstream accuracy provides the independent utility signal.

\subsection{Temporal Routing Stability}

\begin{figure}[tb]
\centering
\includegraphics[width=1.0\linewidth]{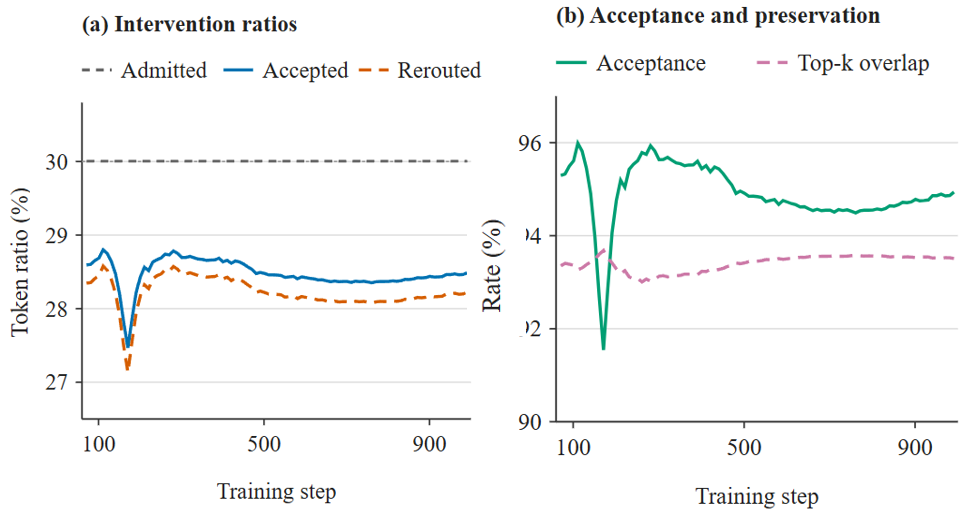}
\caption{Temporal routing stability. (a) Intervention ratios. (b) Conditional acceptance and top-\(k\) overlap.}
\label{fig:routing_dynamics}
\end{figure}

Figure~\ref{fig:routing_dynamics} shows that the aggregate routing behavior remains stable throughout active intervention. After a brief post-warm-up transient, the accepted and rerouted proportions stabilize near \(28.48\%\) and \(28.22\%\), respectively, while conditional acceptance and top-\(k\) overlap remain close to \(94.91\%\) and \(93.41\%\). The absence of progressive drift indicates that the accumulated routing statistics provide a consistent intervention signal during continued pre-training.

\subsection{Component Analysis}

We next assess the contribution of JVP-based sensitivity by removing the JVP term while retaining the activation-evidence component, intervention budget, and acceptance criterion. Because disabling JVP changes the scale of the candidate-relative IEU score, we report both downstream utility and the change in activation evidence, which remains consistently defined across the two variants.

\begin{table}[tb]
\centering
\footnotesize
\setlength{\tabcolsep}{3.8pt}
\begin{tabular}{l r r r r r r}
\toprule
Variant & C-Eval & MMLU & BoolQ & Avg. & Rerouted & $\Delta\bar E$ \\
\midrule
ET‑IEU & 81.71 & 78.95 & 85.14 & 81.93 & 28.22\% & \textbf{$-0.336$} \\
w/o JVP & 81.41 & 79.10 & 83.32 & 81.28 & 28.31\% & $-0.172$ \\
\bottomrule
\end{tabular}
\caption{Effect of JVP‑based sensitivity. A more negative $\Delta\bar E$ indicates a larger reduction in activation evidence.}
\label{tab:jvp_ablation}
\end{table}

With nearly identical rerouting ratios, ET-IEU improves the macro average from 81.28 to 81.93 over the JVP-free variant. It gains 1.82 points on BoolQ and 0.30 on C-Eval, despite a 0.15-point decrease on MMLU. ET-IEU also yields a \(1.95\times\) larger reduction in activation evidence (\(-0.336\) vs. \(-0.172\)), indicating that JVP adds local-sensitivity information beyond activation evidence.

Supplementary Appendix C reports the acceptance-rule ablation under the same  $\rho=0.3$ budget and IEU score.

\subsection{Training Cost and Stability}

Finally, we report wall‑clock training cost under the same 16‑NPU environment. Table~\ref{tab:cost} shows that the current ET‑IEU implementation incurs additional computation for candidate‑wise uncertainty estimation. Nevertheless, all configurations complete continued pre‑training without skipped or NaN iterations, demonstrating stable numerical behavior across different intervention budgets.

\begin{table}[tb]
\centering
\small
\setlength{\tabcolsep}{4.2pt}
\begin{tabular}{l r r r}
\toprule
Setting & Step time (s) & Relative cost & Skipped / NaN \\
\midrule
Vanilla CPT & \textbf{229.95} & \textbf{$1.00\times$} & 0 / 0 \\
ET‑IEU ($\rho=0.2$) & 552.76 & $2.40\times$ & 0 / 0 \\
ET‑IEU ($\rho=0.3$) & 551.47 & $2.40\times$ & 0 / 0 \\
ET‑IEU (Full) & 530.04 & $2.31\times$ & 0 / 0 \\
\bottomrule
\end{tabular}
\caption{Median steady‑state training cost. Relative cost is normalized by Vanilla CPT.}
\label{tab:cost}
\end{table}

Similar runtimes show that fewer reroutes do not yet yield proportional wall-clock savings. Thus, Figure~\ref{fig:pareto} demonstrates routing economy rather than computational acceleration, with sparse candidate evaluation left as the main implementation optimization.

\section{ Conclusion}

We introduced ET-IEU, a training-time framework for refining MoE expert assignment with intrinsic expert uncertainty. ET-IEU combines activation-space evidence deviation and directional local sensitivity, while using router entropy to restrict intervention to ambiguous tokens. On Qwen3-30B-A3B continued pretraining, it improves the reported C-Eval/MMLU/BoolQ average from 81.20 to 81.93. The default $\rho=0.3$  setting reroutes \(28.22\%\) of valid tokens while retaining \(93.41\%\) top-k overlap, matching Full-level utility with substantially fewer expert-set changes. The JVP ablation further shows that local sensitivity contributes under matched rerouting.These results provide initial evidence that selective expert-side uncertainty can refine MoE routing under controlled continued pretraining. Broader model scales and sparse candidate evaluation remain important directions for future work.

\bibliography{aaai2027}

@misc{shazeer2017outrageously,
  title         = {Outrageously Large Neural Networks: The Sparsely-Gated Mixture-of-Experts Layer},
  author        = {Noam Shazeer and Azalia Mirhoseini and Krzysztof Maziarz and Andy Davis and Quoc Le and Geoffrey Hinton and Jeff Dean},
  year          = {2017},
  eprint        = {1701.06538},
  archivePrefix = {arXiv},
  primaryClass  = {cs.LG}
}

@misc{lepikhin2020gshard,
  title         = {GShard: Scaling Giant Models with Conditional Computation and Automatic Sharding},
  author        = {Dmitry Lepikhin and HyoukJoong Lee and Yuanzhong Xu and Dehao Chen and Orhan Firat and Yanping Huang and Maxim Krikun and Noam Shazeer and Zhifeng Chen},
  year          = {2020},
  eprint        = {2006.16668},
  archivePrefix = {arXiv},
  primaryClass  = {cs.CL}
}

@misc{fedus2021switch,
  title         = {Switch Transformers: Scaling to Trillion Parameter Models with Simple and Efficient Sparsity},
  author        = {William Fedus and Barret Zoph and Noam Shazeer},
  year          = {2021},
  eprint        = {2101.03961},
  archivePrefix = {arXiv},
  primaryClass  = {cs.LG}
}

@misc{lo2024closer,
  title         = {A Closer Look into Mixture-of-Experts in Large Language Models},
  author        = {Kai Ming Lo and Zihan Huang and Ziyang Qiu and Zhen Wang and Jin Fu},
  year          = {2024},
  eprint        = {2406.18219},
  archivePrefix = {arXiv},
  primaryClass  = {cs.CL},
  doi           = {10.48550/arXiv.2406.18219}
}

@misc{fan2024towards,
  title         = {Towards an Empirical Understanding of MoE Design Choices},
  author        = {Dian Fan and Benjamin Messmer and Martin Jaggi},
  year          = {2024},
  eprint        = {2402.13089},
  archivePrefix = {arXiv},
  primaryClass  = {cs.LG},
  doi           = {10.48550/arXiv.2402.13089}
}

@misc{arnold2024routing,
  title         = {Routing in Sparsely-Gated Language Models Responds to Context},
  author        = {Sebastian Arnold and Marco Fietta and Deniz Yesilbas},
  year          = {2024},
  eprint        = {2409.14107},
  archivePrefix = {arXiv},
  primaryClass  = {cs.CL},
  doi           = {10.48550/arXiv.2409.14107}
}

@inproceedings{olson2025probing,
  title     = {Probing Semantic Routing in Large Mixture-of-Expert Models},
  author    = {Miles L. Olson and others},
  booktitle = {Findings of the Association for Computational Linguistics: EMNLP 2025},
  pages     = {18263--18278},
  year      = {2025},
  month     = {12},
  doi       = {10.18653/v1/2025.findings-emnlp.991}
}

@misc{therien2025continual,
  title         = {Continual Pre-training of MoEs: How Robust Is Your Router?},
  author        = {Bastien Th{\'e}rien and others},
  year          = {2025},
  eprint        = {2503.05029},
  archivePrefix = {arXiv},
  primaryClass  = {cs.CL},
  doi           = {10.48550/arXiv.2503.05029}
}

@misc{yoon2026when,
  title         = {When Are Experts Misrouted? Counterfactual Routing Analysis in Mixture-of-Experts Language Models},
  author        = {Y. Yoon and S. Wang and W. Chen and J. Ok},
  year          = {2026},
  month         = {5}
}

@misc{wu2024gw,
  title         = {GW-MoE: Resolving Uncertainty in MoE Router with Global Workspace Theory},
  author        = {Hao Wu and Ziyang Qiu and Zhen Wang and Hao Zhao and Jin Fu},
  year          = {2024},
  eprint        = {2406.12375},
  archivePrefix = {arXiv},
  primaryClass  = {cs.CL},
  doi           = {10.48550/arXiv.2406.12375}
}

@inproceedings{park2025many,
  title     = {How Many Experts Are Enough? Towards Optimal Semantic Specialization for Mixture-of-Experts},
  author    = {Seungwon Park and Namhoon Park},
  booktitle = {Proceedings of the AAAI Conference on Artificial Intelligence},
  pages     = {24792--24800},
  year      = {2026},
  month     = {2},
  doi       = {10.1609/aaai.v40i16.30123}
}

@inproceedings{chen2026uncertainty,
  title     = {Uncertainty-Aware Routing for Principled Alignment with MoE Dynamics},
  author    = {Y. Chen and others},
  booktitle = {Proceedings of the 64th Annual Meeting of the Association for Computational Linguistics (Volume 1: Long Papers)},
  year      = {2026},
  month     = {7},
  doi       = {10.18653/v1/2026.acl-long.1801}
}

@misc{li2026variational,
  title         = {Variational Routing: A Scalable Bayesian Framework for Calibrated Mixture-of-Experts Transformers},
  author        = {A. Li and M. Wicker},
  year          = {2026},
  eprint        = {2603.09453},
  archivePrefix = {arXiv},
  primaryClass  = {cs.LG},
  doi           = {10.48550/arXiv.2603.09453}
}

@misc{ahdritz2024distinguishing,
  title         = {Distinguishing the Knowable from the Unknowable with Language Models},
  author        = {G. Ahdritz and T. Qin and N. Vyas and B. Barak and B. L. Edelman},
  year          = {2024},
  eprint        = {2402.03563},
  archivePrefix = {arXiv},
  primaryClass  = {cs.LG},
  doi           = {10.48550/arXiv.2402.03563}
}

@misc{cohen2025pretrained,
  title         = {Pretrained LLMs Learn Multiple Types of Uncertainty},
  author        = {R. Cohen and O. Fahn and G. de Melo},
  year          = {2025},
  eprint        = {2505.21218},
  archivePrefix = {arXiv},
  primaryClass  = {cs.CL},
  doi           = {10.48550/arXiv.2505.21218}
}

@inproceedings{gao2025flue,
  title     = {FLUE: Streamlined Uncertainty Estimation for Large Language Models},
  author    = {S. Gao and T. Gong and Z. Lin and R. Xu and H. Zhou and J. Li},
  booktitle = {Proceedings of the AAAI Conference on Artificial Intelligence},
  pages     = {16745--16753},
  year      = {2025},
  month     = {2},
  doi       = {10.1609/aaai.v39i16.33840}
}

@inproceedings{bu2026sampling,
  title     = {Sampling-Free Uncertainty Quantification via Hidden State Dynamics in Language Models},
  author    = {Y. Bu and others},
  booktitle = {Proceedings of the AAAI Conference on Artificial Intelligence},
  pages     = {30104--30111},
  year      = {2026},
  month     = {2},
  doi       = {10.1609/aaai.v40i36.40259}
}

@inproceedings{zheng2019self,
  title     = {Self-Supervised Mixture-of-Experts by Uncertainty Estimation},
  author    = {Z. Zheng and others},
  booktitle = {Proceedings of the AAAI Conference on Artificial Intelligence},
  pages     = {5933--5940},
  year      = {2019},
  month     = {1},
  doi       = {10.1609/AAAI.V33I01.33015933}
}

@inproceedings{dikkala2023benefits,
  title     = {On the Benefits of Learning to Route in Mixture-of-Experts Models},
  author    = {N. Dikkala and N. Ghosh and R. Meka and R. Panigrahy and N. Vyas and X. Wang},
  booktitle = {Proceedings of the 2023 Conference on Empirical Methods in Natural Language Processing},
  pages     = {9376--9396},
  year      = {2023},
  month     = {12},
  doi       = {10.18653/v1/2023.emnlp-main.583}
}

@inproceedings{ke2023continual,
  title     = {Continual Pre-training of Language Models},
  author    = {Z. Ke and Y. Shao and H. Lin and T. Konishi and G. Kim and B. Liu},
  booktitle = {International Conference on Learning Representations},
  year      = {2023},
  month     = {5}
}

@misc{yildiz2024investigating,
  title         = {Investigating Continual Pretraining in Large Language Models: Insights and Implications},
  author        = {Caugatay Yildiz and N. K. Ravichandran and P. Punia and M. Bethge and B. Ermis},
  year          = {2024},
  eprint        = {2402.17400},
  archivePrefix = {arXiv},
  primaryClass  = {cs.CL},
  doi           = {10.48550/arXiv.2402.17400}
}

@misc{wang2025learning,
  title         = {Learning Dynamics in Continual Pre-Training for Large Language Models},
  author        = {X. Wang and H. Tissue and L. Wang and L. Li and D. Zeng},
  year          = {2025},
  eprint        = {2505.07796},
  archivePrefix = {arXiv},
  primaryClass  = {cs.CL},
  doi           = {10.48550/arXiv.2505.07796}
}

@misc{hyeon2026retraining,
  title         = {Is Retraining-Free Enough? The Necessity of Router Calibration for Efficient MoE Compression},
  author        = {S. Hyeon and J. Do},
  year          = {2026},
  eprint        = {2603.02217},
  archivePrefix = {arXiv},
  primaryClass  = {cs.CL},
  doi           = {10.48550/arXiv.2603.02217}
}

@misc{zhou2024moe,
  title         = {MoE-LPR: Multilingual Extension of Large Language Models through Mixture-of-Experts with Language Priors Routing},
  author        = {H. Zhou and others},
  year          = {2024},
  eprint        = {2408.11396},
  archivePrefix = {arXiv},
  primaryClass  = {cs.CL},
  doi           = {10.48550/arXiv.2408.11396}
}

@misc{kadavath2022language,
  title         = {Language Models (Mostly) Know What They Know},
  author        = {S. Kadavath and others},
  year          = {2022},
  eprint        = {2207.05221},
  archivePrefix = {arXiv},
  primaryClass  = {cs.LG},
  doi           = {10.48550/arXiv.2207.05221}
}

@inproceedings{xiao2022uncertainty,
  title     = {Uncertainty Quantification with Pre-trained Language Models},
  author    = {Y. Xiao and P. Liang and U. Bhatt and W. Neiswanger and R. Salakhutdinov and L. Morency},
  booktitle = {Proceedings of the 2022 Conference on Empirical Methods in Natural Language Processing},
  pages     = {7273--7284},
  year      = {2022},
  month     = {12},
  doi       = {10.18653/v1/2022.emnlp-main.497}
}

@misc{chen2022close,
  title         = {A Close Look into the Calibration of Pre-trained Language Models},
  author        = {Y. Chen and L. Yuan and Z. Liu and H. Ji},
  year          = {2022},
  eprint        = {2211.00151},
  archivePrefix = {arXiv},
  primaryClass  = {cs.CL},
  doi           = {10.48550/arXiv.2211.00151}
}

@misc{zhou2025can,
  title         = {Can LLMs Detect Their Confabulations?},
  author        = {T. Zhou and J. Medina and S. Chawla},
  year          = {2025},
  eprint        = {2508.08139},
  archivePrefix = {arXiv},
  primaryClass  = {cs.CL},
  doi           = {10.48550/arXiv.2508.08139}
}

@article{chang2023characterizing,
  title   = {Characterizing Learning Curves During Language Model Pre-Training},
  author  = {Tyler A. Chang and Benjamin Bergen and Zhuowen Tu},
  journal = {Transactions of the Association for Computational Linguistics},
  volume  = {12},
  pages   = {1346--1362},
  year    = {2024},
  doi     = {10.1162/tacl_a_00708}
}

@inproceedings{thirukovalluru2024sequence,
  title     = {Sequence Reducible Holdout Loss},
  author    = {R. Thirukovalluru and N. Monath and B. Dhingra and S. Wiseman},
  booktitle = {Proceedings of the 2024 Joint International Conference on Computational Linguistics, Language Resources and Evaluation (LREC-COLING 2024)},
  year      = {2024},
  month     = {5}
}

@inproceedings{lin2024not,
  title     = {Not All Tokens Are What You Need for Pretraining},
  author    = {Z.-W. Lin and others},
  booktitle = {Advances in Neural Information Processing Systems 37},
  year      = {2024},
  month     = {12}
}

@misc{xie2024mode,
  title         = {MoDE: A Mixture-of-Experts Model with Mutual Distillation},
  author        = {Z. Xie and others},
  year          = {2024},
  eprint        = {2402.00893},
  archivePrefix = {arXiv},
  primaryClass  = {cs.LG},
  doi           = {10.48550/arXiv.2402.00893}
}

@misc{raffel2020exploring,
  title         = {Exploring the Limits of Transfer Learning with a Unified Text-to-Text Transformer},
  author        = {Colin Raffel and Noam Shazeer and Adam Roberts and Katherine Lee and Sharan Narang and Michael Matena and Yanqi Zhou and Wei Li and Peter J. Liu},
  year          = {2020},
  eprint        = {1910.10683},
  archivePrefix = {arXiv},
  primaryClass  = {cs.LG},
  doi           = {10.48550/arXiv.1910.10683}
}

@misc{huang2023ceval,
  title         = {C-Eval: A Multi-Level Multi-Discipline Chinese Evaluation Suite for Foundation Models},
  author        = {Yuzhen Huang and Yuzhuo Bai and Zhihao Zhu and Junlei Zhang and Jinghan Zhang and Tangjun Su and Junteng Liu and Chuancheng Lv and Yikai Zhang and Jiayi Lei and Yao Fu and Maosong Sun and Junxian He},
  year          = {2023},
  eprint        = {2305.08322},
  archivePrefix = {arXiv},
  primaryClass  = {cs.CL},
  doi           = {10.48550/arXiv.2305.08322}
}

@misc{hendrycks2021measuring,
  title         = {Measuring Massive Multitask Language Understanding},
  author        = {Dan Hendrycks and Collin Burns and Steven Basart and Andy Zou and Mantas Mazeika and Dawn Song and Jacob Steinhardt},
  year          = {2021},
  eprint        = {2009.03300},
  archivePrefix = {arXiv},
  primaryClass  = {cs.CL},
  doi           = {10.48550/arXiv.2009.03300}
}

@misc{clark2019boolq,
  title         = {BoolQ: Exploring the Surprising Difficulty of Natural Yes/No Questions},
  author        = {Christopher Clark and Kenton Lee and Ming-Wei Chang and Tom Kwiatkowski and Michael Collins and Kristina Toutanova},
  year          = {2019},
  eprint        = {1905.10044},
  archivePrefix = {arXiv},
  primaryClass  = {cs.CL},
  doi           = {10.48550/arXiv.1905.10044}
}


\appendix

\setcounter{equation}{0}
\setcounter{table}{0}
\setcounter{figure}{0}
\renewcommand{\theequation}{A.\arabic{equation}}
\renewcommand{\thetable}{S\arabic{table}}
\renewcommand{\thefigure}{S\arabic{figure}}

\section{Appendix A: Analytic RMS-JVP for SwiGLU Experts}
\label{app:jvp}

This section gives the analytic Jacobian-vector product (JVP) used to
compute the local-instability term in Eq.~(12) of the main paper. We use
the same row-vector convention. For expert $e$ at layer $l$, split the
first projection into gate and up components,
\begin{equation}
q=hW_{g,e}^{(l)}, \qquad u=hW_{u,e}^{(l)},
\end{equation}
and write its SwiGLU activation and output as
\begin{equation}
a(h)=\operatorname{SiLU}(q)\odot u,\qquad
f_e^{(l)}(h)=a(h)W_{2,e}^{(l)}.
\end{equation}
For a direction $v$, the directional changes of the two projections are
\begin{equation}
\dot q=vW_{g,e}^{(l)}, \qquad \dot u=vW_{u,e}^{(l)}.
\end{equation}
Let $\sigma(\cdot)$ denote the logistic sigmoid. The element-wise
derivative of SiLU is
\begin{equation}
\operatorname{SiLU}'(q)
=\sigma(q)+q\odot\sigma(q)\odot\bigl(1-\sigma(q)\bigr).
\end{equation}
Applying the product rule to the gated activation gives
\begin{equation}
\dot a=
\bigl(\operatorname{SiLU}'(q)\odot\dot q\bigr)\odot u
+\operatorname{SiLU}(q)\odot\dot u.
\end{equation}
The required JVP is therefore
\begin{equation}
J_{f_e^{(l)}}(h)v
=
\left[
\bigl(\operatorname{SiLU}'(q)\odot\dot q\bigr)\odot u
+\operatorname{SiLU}(q)\odot\dot u
\right]W_{2,e}^{(l)}.
\label{eq:analytic-jvp}
\end{equation}
ET-IEU evaluates Eq.~\eqref{eq:analytic-jvp} only for statistically valid
candidates in the final MoE layer and converts it to the scalar
local-instability score
\begin{equation}
U_{\mathrm{jvp}}(h,e)
=\sqrt{\frac{1}{d}\left\|J_{f_e^{(l)}}(h)v\right\|_2^2}.
\end{equation}
This computation uses two directional linear projections and the existing
expert weights; it does not instantiate a $d\times d$ Jacobian or add
trainable parameters.

\FloatBarrier
\section{Appendix B: Reproducibility Details}
\label{app:setup}

\subsection{Model and Continued-Pretraining Configuration}

All runs start from the same Qwen3-30B-A3B checkpoint and use the same C4
sample order. The training objective, optimizer, learning-rate schedule,
and distributed configuration are held fixed across Vanilla CPT, the
intervention-budget variants, and the component ablations.
Table~\ref{tab:train-config} lists the complete configuration.

\begin{table*}[t]
\centering
\small
\begin{tabular}{ll@{\qquad}ll}
\hline
\textbf{Category} & \textbf{Setting} & \textbf{Category} & \textbf{Setting} \\
\hline
Backbone & Qwen3-30B-A3B & Training corpus & C4 \\
Transformer layers & 48 & Training steps & 1,000 \\
Hidden / FFN size & 2,048 / 6,144 & Sequence length & 8,192 \\
Attention heads / query groups & 32 / 4 & Micro / global batch & 1 / 256 \\
Experts / activated experts & 128 / 8 & Tokens per step & 2,097,152 \\
Expert intermediate size & 768 & Total training tokens & 2.097B \\
Precision & BF16 & Optimizer & Adam ($\beta_1=0.9,\beta_2=0.95$) \\
Peak / minimum learning rate & $1.25{\times}10^{-6}$ / $1.25{\times}10^{-7}$
& Weight decay & 0.1 \\
Schedule & Cosine decay & LR warm-up & 1\% of training \\
Gradient clipping & 1.0 & Attention / hidden dropout & 0 / 0 \\
MoE auxiliary-loss coefficient & 0.001 & Random seed & 42 \\
Hardware & 16 Ascend 910B NPUs & Software precision path & CANN 8.0.0, BF16 \\
Parallelism & DP1--TP4--PP2--CP2--EP1 & Token dispatcher & All-to-all \\
Recomputation & Full block recomputation & Sequence parallelism & Enabled \\
\hline
\end{tabular}
\caption{Continued-pretraining and distributed-system configuration. DP,
TP, PP, CP, and EP denote data, tensor, pipeline, context, and expert
parallelism, respectively.}
\label{tab:train-config}
\end{table*}

\subsection{ET-IEU Configuration}

The pretrained router activates $k=8$ experts per token. ET-IEU expands
the local candidate set to $m=2k=16$ and leaves the original router logits
responsible for the final mixture weights. Routing-conditioned statistics
are collected for 64 warm-up steps and accumulated every 16 steps.
Evidence uncertainty is evaluated in each MoE layer, whereas RMS-JVP is
used only in the final MoE layer. The default intervention budget is
$\rho=0.3$; $\rho=0.2$ and Full are used for sensitivity analysis.
``Full'' removes the high-entropy budget gate but retains candidate
validity, IEU-based reranking, and the acceptance rule.

\begin{table}[t]
\centering
\small
\begin{tabular}{lc}
\hline
\textbf{ET-IEU setting} & \textbf{Value} \\
\hline
Original active set $k$ & 8 \\
Candidate-set size $m$ & 16 \\
Statistics warm-up & 64 steps \\
Statistics update interval & 16 steps \\
Routing diagnostic interval & 10 steps \\
Default entropy budget $\rho$ & 0.3 \\
Sensitivity budgets & 0.2 and Full \\
JVP application & Final MoE layer only \\
Candidate normalization & Masked, token-wise $z$-score \\
Final mixture weights & Original router logits \\
\hline
\end{tabular}
\caption{ET-IEU-specific configuration.}
\label{tab:etieu-config}
\end{table}

\subsection{Downstream Evaluation}

We evaluate the final checkpoints with the MindSpeed-LLM task adapters on
C-Eval, MMLU, and BoolQ. The evaluated splits contain 12,342, 14,042, and
3,270 instances, respectively. The same checkpoint-conversion path,
tokenizer, task data, and evaluator configuration are used for every model
variant. Generation is deterministic (\texttt{do\_sample=False}), uses
one output per prompt, and permits at most two new tokens. Chat templating
is disabled. C-Eval and MMLU use the evaluator's standard multiple-choice
formatting, while BoolQ uses its alternative Boolean-question formatting.
The task adapters map outputs to the corresponding labels; empty or
unrecognized outputs are counted as incorrect.

\begin{table}[t]
\centering
\small
\begin{tabular}{lccc}
\hline
& \textbf{C-Eval} & \textbf{MMLU} & \textbf{BoolQ} \\
\hline
Split & Test & Test & Dev \\
Instances & 12,342 & 14,042 & 3,270 \\
Output labels & A--D & A--D & A/B \\
Max. new tokens & 2 & 2 & 2 \\
Sampling & Off & Off & Off \\
Chat template & Off & Off & Off \\
Alternative prompt & Off & Off & On \\
\hline
\end{tabular}
\caption{Downstream evaluation configuration. No task-specific fine-tuning
is performed.}
\label{tab:eval-config}
\end{table}

\FloatBarrier
\section{Appendix C: Acceptance-Rule Ablation}
\label{app:acceptance}

The acceptance rule is designed as an objective-consistency safeguard
rather than a separate accuracy-optimization component. By Eq.~(24) of
the main paper, a proposed set is adopted only if
\[
U^{(l)}_{t,\mathrm{prop}} < U^{(l)}_{t,\mathrm{orig}};
\]
otherwise, the original top-$k$ set is retained. The rule therefore gives
a pointwise monotonicity guarantee under the candidate-relative IEU
criterion, although it does not guarantee lower language-modeling loss.

We disable only this final filtering test while retaining the same
initialization, sample order, $\rho=0.3$ entropy budget, candidate set,
IEU score, and JVP computation. In the w/o-Acceptance variant, every
entropy-eligible proposal is applied directly, whether or not it lowers
the mean candidate-relative IEU score.

\begin{table}[t]
\centering
\small
\setlength{\tabcolsep}{4pt}
\begin{tabular}{lrrrr}
\hline
\textbf{Variant} & \textbf{C-Eval} & \textbf{MMLU}
& \textbf{BoolQ} & \textbf{Avg.} \\
\hline
ET-IEU ($\rho=0.3$) & 81.71 & 78.95 & 85.14 & 81.93 \\
w/o Acceptance & 81.66 & 79.27 & 84.98 & 81.97 \\
\hline
\end{tabular}
\caption{Downstream accuracy (\%) for the acceptance-rule ablation. Both
variants use the same $\rho=0.3$ intervention budget and candidate-relative
IEU score.}
\label{tab:acceptance-supp}
\end{table}

Using unrounded scores, the w/o-Acceptance checkpoint obtains 81.6561 on
C-Eval, 79.2693 on MMLU, and 84.9847 on BoolQ, giving a macro-average of
81.9700. Relative to complete ET-IEU, the changes are $-0.0568$, $+0.3204$,
and $-0.1529$ points, respectively, and $+0.0369$ points on the average.
The numerically small aggregate difference shows that the reported gain
does not hinge on the acceptance filter. Instead, the rule provides a
conservative consistency guarantee at little aggregate accuracy cost.
The 94.91\% conditional acceptance rate of complete ET-IEU further shows
that most entropy-eligible proposals already agree with the IEU criterion,
which helps explain the limited performance difference. The mixed
task-level changes do not support a uniform accuracy effect.

\FloatBarrier
\section{Appendix D: Statistical Reliability of Downstream Results}
\label{app:bootstrap}

We supplement aggregate accuracy with a paired nonparametric bootstrap
over aligned evaluation instances. For each replicate, paired model
outcomes are sampled with replacement and the ET-IEU--Vanilla accuracy
difference is recomputed. C-Eval sampling is performed independently
within each of its 52 subjects and then aggregated by the original subject
sizes; BoolQ is resampled over its development instances. We use 100,000
replicates, a fixed seed of 2027, and percentile 95\% confidence intervals.

\begin{table}[t]
\centering
\small
\setlength{\tabcolsep}{3.8pt}
\begin{tabular}{l r r r p{2.6cm}}
\hline
\textbf{Dataset} & \textbf{$N$} & \textbf{Vanilla} & \textbf{ET-IEU}
& \textbf{$\Delta$ [95\% CI]} \\
\hline
C-Eval & 12,342 & 81.591 & 81.713
& $+0.122$ \newline $[-0.219,\,+0.462]$ \\
BoolQ & 3,270 & 83.211 & 85.138
& $+1.927$ \newline $[+1.162,\,+2.722]$ \\
\hline
\end{tabular}
\caption{Paired bootstrap results. Accuracies, differences, and confidence
limits are reported in percentage points.}
\label{tab:bootstrap}
\end{table}

The C-Eval interval includes zero, so the small positive difference is
best interpreted as preservation of knowledge-intensive performance. In
contrast, the BoolQ interval remains strictly positive, supporting a
reliable improvement on the task that contributes most to the reported
macro-average gain. We do not attach an item-level interval to MMLU
because the textual evaluator trace does not retain a complete one-to-one
paired record for all instances; its aggregate accuracy is therefore
reported without a significance claim.

\FloatBarrier
\section{Appendix E: Local-Sensitivity Ablation}
\label{app:jvp-ablation}

The JVP ablation retains activation-space evidence, the $\rho=0.3$
high-entropy gate, and the acceptance rule. Its realized rerouting ratio
is 28.31\%, closely matching the 28.22\% of complete ET-IEU. As shown in
Table~\ref{tab:jvp-supp}, incorporating local sensitivity raises the
three-task macro-average by 0.65 points. The improvement is concentrated
on BoolQ and C-Eval, while the JVP-free variant is 0.15 points higher on
MMLU. The complete criterion also produces a $1.95\times$ larger reduction
in activation evidence ($-0.336$ versus $-0.172$). These results support
JVP as complementary candidate-level information under a matched
intervention frequency.

\begin{table}[t]
\centering
\small
\setlength{\tabcolsep}{3.5pt}
\begin{tabular}{lrrrrrr}
\hline
\textbf{Variant} & \textbf{C-Eval} & \textbf{MMLU} & \textbf{BoolQ}
& \textbf{Avg.} & \textbf{Rerouted} & $\Delta\bar E$ \\
\hline
ET-IEU & 81.71 & 78.95 & 85.14 & 81.93 & 28.22\% & $-0.336$ \\
w/o JVP & 81.41 & 79.10 & 83.32 & 81.28 & 28.31\% & $-0.172$ \\
\hline
\end{tabular}
\caption{JVP ablation under a matched intervention frequency.
$\Delta\bar E$ is the change in activation-space evidence; more negative
values indicate a larger reduction.}
\label{tab:jvp-supp}
\end{table}

\FloatBarrier
\section{Appendix F: Training Efficiency and Memory}
\label{app:efficiency}

Table~\ref{tab:efficiency} expands the wall-clock comparison in the main
paper. Step time is the median over iterations 101--999, excluding
initialization and early warm-up. Throughput is computed as
$256\times8192$ training tokens divided by the median step time. Logged
maximum allocation is the largest per-rank value reported after the first
iteration. All runs use the same 16-NPU configuration.

\begin{table}[t]
\centering
\small
\setlength{\tabcolsep}{4pt}
\begin{tabular}{lrrrr}
\hline
\textbf{Setting} & \textbf{Step (s)} & \textbf{Tok./s}
& \textbf{Rel. cost} & \textbf{Max alloc.} \\
\hline
Vanilla CPT & 229.95 & 9,120 & $1.00\times$ & 43.30 GiB \\
ET-IEU ($\rho=0.2$) & 552.76 & 3,794 & $2.40\times$ & 43.43 GiB \\
ET-IEU ($\rho=0.3$) & 551.47 & 3,803 & $2.40\times$ & 43.43 GiB \\
ET-IEU (Full) & 530.04 & 3,957 & $2.31\times$ & 43.43 GiB \\
\hline
\end{tabular}
\caption{Steady-state training efficiency. Throughput is aggregate
training-token throughput, and maximum allocation is the logged per-rank
peak.}
\label{tab:efficiency}
\end{table}

The current implementation increases step time because it evaluates
candidate-wise expert evidence and the final-layer analytic JVP before
dispatching the selected experts. The additional peak allocation is only
0.13 GiB per rank, indicating that the principal cost is computation
rather than persistent memory. Similar runtimes across the ET-IEU budgets
further show that candidate probing is currently dense within the local
top-$m$ set; fewer accepted reroutes do not yet translate into proportional
wall-clock savings. The efficiency result therefore distinguishes routing
economy from computational acceleration and motivates sparse candidate
evaluation as an implementation-level optimization.

\FloatBarrier
\section{Appendix G: Routing Diagnostics and Aggregation}
\label{app:metrics}

Routing statistics are computed over 93 post-warm-up measurement points
at ten-step intervals. Unless stated otherwise, ratios are normalized over
tokens with at least two statistically valid candidates.

\paragraph{Metric definitions.}
The \emph{admitted ratio} is the fraction of statistically valid tokens
selected by the high-entropy budget gate; its target is $\rho$. The
\emph{accepted ratio} is the fraction whose proposed top-$k$ set passes
Eq.~(24), and \emph{conditional acceptance} divides accepted by admitted
tokens. The \emph{rerouted ratio} counts tokens for which the final and
original top-$k$ sets differ by at least one expert; pure reordering is
not counted. \emph{Top-$k$ overlap} is the mean set intersection
$|S_t^{\mathrm{final}}\cap S_t^{\mathrm{orig}}|/k$. Finally,
$\Delta\bar U$ is the mean candidate-relative IEU after reranking minus
that before reranking; negative values indicate lower IEU under the
ET-IEU criterion. Expert-load CV is computed from the final dispatched
token counts, while the JVP nonzero ratio verifies activation of the
final-layer local-sensitivity branch.

For the default setting, the mean admitted, accepted, and rerouted ratios
are 30.00\%, 28.48\%, and 28.22\%, respectively. The 0.26-point gap
between accepted and rerouted tokens represents accepted proposals whose
top-$k$ membership is unchanged. The resulting assignments retain
93.41\% top-$k$ overlap and reduce mean candidate-relative IEU score from
$-0.238$ to $-0.506$, corresponding to $\Delta\bar U=-0.268$.
Together with the stable temporal traces in Fig.~4 of the main paper,
these values show that intervention remains selective after the routing
statistics become active.

\FloatBarrier

\cleardoublepage 

\end{document}